\documentclass[letterpaper,10pt,conference]{ieeeconf}

\IEEEoverridecommandlockouts
\usepackage[T1]{fontenc}
\usepackage{amsmath}
\usepackage{amssymb}
\usepackage{booktabs}
\usepackage{cite}
\usepackage{graphicx}
\usepackage[hyphens]{url}
\usepackage{tikz}
\usepackage{fontawesome5}
\usepackage[hidelinks]{hyperref}
\usetikzlibrary{arrows.meta,positioning,calc,shapes.geometric}
\definecolor{EAGblue}{HTML}{0077BB}
\definecolor{EAGorange}{HTML}{EE7733}

\newcommand{\pol}[1]{\texttt{\MakeUppercase{#1}}}

\title{\LARGE \bf EAG: Evidence--Authority Governance for Assistive Robot Delivery}

\author{Zoe Li$^{1}$, Andy Peng$^{2}$, and Xu Chen$^{1}$%
\thanks{$^{1}$Z. Li and X. Chen are with the Mechatronics, Automation, and Control Systems (MACS) Laboratory, Department of Mechanical Engineering, University of Washington, Seattle, WA 98195, USA.
        {\tt\small xli431@uw.edu; chx@uw.edu}}
\thanks{$^{2}$A. Peng is an independent researcher, Seattle, WA, USA.
        {\tt\small pengandy.build@gmail.com}}
\thanks{X. Chen is the principal investigator for this project.}
\thanks{Corresponding author: Zoe Li (xli431@uw.edu).}}

\begin{document}
\maketitle
\thispagestyle{empty}
\pagestyle{empty}

\begin{abstract}
Consider a robot delivering medication to a person with limited mobility. It pauses at a blocked doorway. After the obstacle is removed, the robot still blocks the depth camera's view. What evidence is enough to resume delivery? Evidence--Authority Governance (EAG) checks whether observations are current, what decisions they can support, and whether reports reuse the same measurement. It records why the robot is advised to continue, pause, or observe again. In offline replay of 160 simulated runs, EAG reduced recommendations to continue under conditions labeled unsafe from 29.6\% to 26.4\% compared with a policy using the latest readings. Under conditions labeled safe, continuation also fell, from 92.3\% to 81.9\%. At comparable error rates, EAG showed no advantage in safe continuation. In 540 simulated recovery runs without cameras, a timer requiring fresh stability evidence reproduced EAG's release decisions. Scripted tests showed when conflicting evidence and reused measurements changed EAG's recommendations. In a moving-robot replay, both policies requested another observation at reviewed points where the depth view remained blocked after obstacle removal. Median policy processing time was $3.15\,\mu\text{s}$. EAG makes recovery advice auditable by recording why it recommends waiting and what evidence would support resumption.
\end{abstract}

\begin{keywords}
assistive robotics, trustworthy autonomy, multisensor fusion, failure memory, safety governance, service restoration
\end{keywords}

\section{Introduction}
A robot delivering medication to a person with limited mobility approaches a doorway. Its camera sees a clear route, but its footing sensor reports instability. Continuing can put the delivery at risk. Staying paused after the footing recovers can delay needed assistance.

\begin{figure*}[t]
\centering
\begin{tikzpicture}[yscale=.79,font=\sffamily\scriptsize,
  title/.style={font=\sffamily\bfseries\footnotesize,anchor=west,inner sep=0pt},
  item/.style={anchor=west,inner sep=0pt,align=left},
  flow/.style={-{Stealth[length=2mm]},line width=.7pt,draw=black!60},
  box/.style={rounded corners=3pt,draw=black!28,line width=.55pt},
  sep/.style={draw=black!16,line width=.45pt}]
% A: scenario, observations, governance, and recommendations.
\node[title] at (0,0) {(a) From sensing to action recommendations};
\draw[box,fill=black!2] (0,-.30) rectangle (3.05,-3.59);
\draw[box,fill=white] (3.42,-.30) rectangle (6.66,-3.59);
\draw[box,draw=EAGblue!75!black,fill=EAGblue!5,line width=.85pt] (7.04,-.30) rectangle (11.41,-3.59);
\draw[box,fill=black!2] (11.80,-.30) rectangle (17,-3.59);
\node[title] at (.19,-.64) {Delivery scenario};
\node[inner sep=0pt] at (1.52,-1.87) {\includegraphics[height=1.45cm]{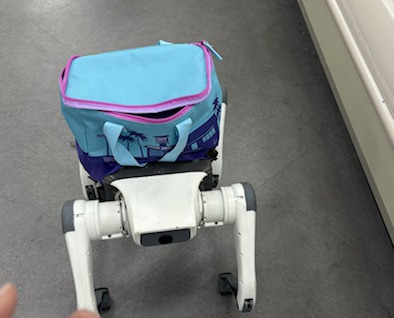}};
\node[align=center,font=\sffamily\scriptsize] at (1.52,-3.14) {Physical robot test};
\node[title] at (3.62,-.64) {Evidence streams};
\node[item] at (3.63,-1.26) {\textcolor{EAGblue!80!black}{\faCamera}\quad RGB-D route};
\node[item] at (3.63,-1.84) {\textcolor{EAGblue!80!black}{\faHandPaper}\quad Foot contact};
\node[item] at (3.63,-2.42) {\textcolor{EAGblue!80!black}{\faIcon{expand-arrows-alt}}\quad Body/joint state};
\node[item] at (3.63,-3.00) {\textcolor{EAGorange!58!black}{\faExclamationTriangle}\quad Model surprise};
\node[title,text=EAGblue!72!black] at (7.23,-.64) {\faIcon{shield-alt}\ Evidence--authority checks};
\draw[sep] (7.23,-.94) -- (11.20,-.94);
\node[item] at (7.24,-1.37) {\faClock\quad \textbf{Validity}\\\phantom{\faClock\quad} Source, time and task scope};
\node[item] at (7.24,-2.13) {\faKey\quad \textbf{Authority}\\\phantom{\faKey\quad} Inform, restrict or aid release};
\node[item] at (7.24,-2.90) {\faLink\quad \textbf{Independent release}\\\phantom{\faLink\quad} Required inputs, distinct origins};
\node[title] at (12,-.64) {Advisory output};
\draw[sep] (12,-.94) -- (16.78,-.94);
\node[item] at (12.02,-1.26) {\textcolor{EAGblue!72!black}{\faCheck}\enspace \textbf{Proceed}};
\node[item] at (14.01,-1.26) {Qualified release support};
\node[item] at (12.02,-1.77) {\textcolor{EAGorange!58!black}{\faPause}\enspace \textbf{Hold}};
\node[item] at (14.01,-1.77) {Active restriction};
\node[item] at (12.02,-2.28) {\faEye\enspace \textbf{Reobserve}};
\node[item] at (14.01,-2.28) {Missing / shared support};
\node[item] at (12.02,-2.79) {\faUser\enspace \textbf{Escalate}};
\node[item] at (14.01,-2.79) {Conflicting valid evidence};
\node[item,text=black!65] at (12.02,-3.31) {Decision and evidence references};
\draw[flow] (3.08,-1.96) -- (3.39,-1.96);
\draw[flow] (6.69,-1.96) -- (7.01,-1.96);
\draw[flow] (11.44,-1.96) -- (11.77,-1.96);
\node[item,text=EAGblue!65!black] at (.02,-3.97) {\faClock\quad Expiry removes a restriction's decision authority. The event stays in the record, and resumption still requires valid, independent support.};
% B: proposed paired, offline studies.
\node[title] at (0,-4.57) {(b) Paired offline evaluation};
\draw[box,fill=black!2] (0,-4.87) rectangle (5.22,-6.51);
\draw[box,fill=black!2] (5.64,-4.87) rectangle (11.10,-6.51);
\draw[box,fill=black!2] (11.52,-4.87) rectangle (17,-6.51);
\node[title] at (.20,-5.17) {\faDatabase\enspace Simulation episodes};
\node[item] at (.20,-5.70) {\textbf{Study 1} Multimodal conflicts (8 cells)};
\node[item] at (.20,-6.15) {\textbf{Study 2} Camera-free recovery (54 cells)};
\node[title] at (5.84,-5.17) {\faIcon{sync-alt}\enspace Three-policy replay};
\node[item] at (5.84,-5.70) {Latest-value, validity-only, authority-governed};
\node[item,text=black!68] at (5.84,-6.15) {Identical episode traces across policies};
\node[title] at (11.72,-5.17) {\faBalanceScale\enspace Paired outcomes};
\node[item] at (11.72,-5.70) {\textbf{Safety} \enspace Unsupported continuation};
\node[item] at (11.72,-6.15) {\textbf{Availability} \enspace Post-recovery overblocking};
\draw[flow] (5.25,-5.70) -- (5.61,-5.70);
\draw[flow] (11.13,-5.70) -- (11.49,-5.70);
\end{tikzpicture}
\caption{Evidence--authority governance for assistive delivery. (a) Source-linked observations support advisory recommendations with traceable reasons. Prediction surprise can inform or restrict the decision. Release requires qualified support. The photo shows the quadruped used for the physical robot tests. Studies 1 and 2 use simulated ANYmal-C. (b) The two ANYmal-C simulation studies replay identical episode traces across three policies without actuation.}
\label{fig:eag_overview}
\end{figure*}
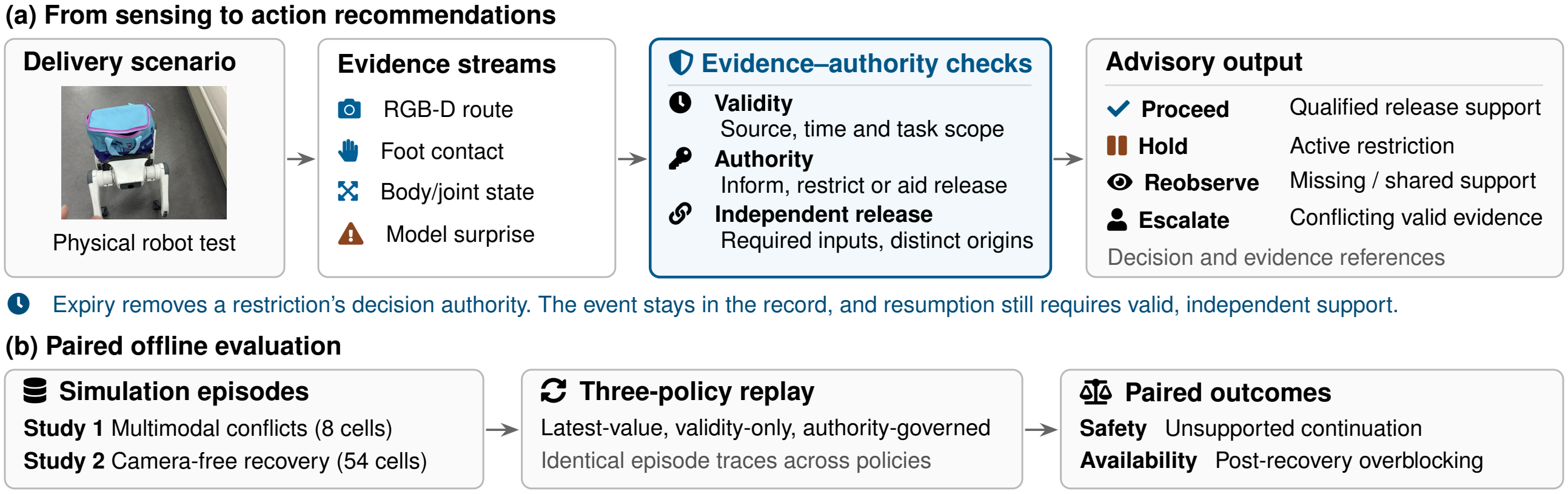

\begin{figure*}[!t]
\centering
\includegraphics[width=.89\textwidth]{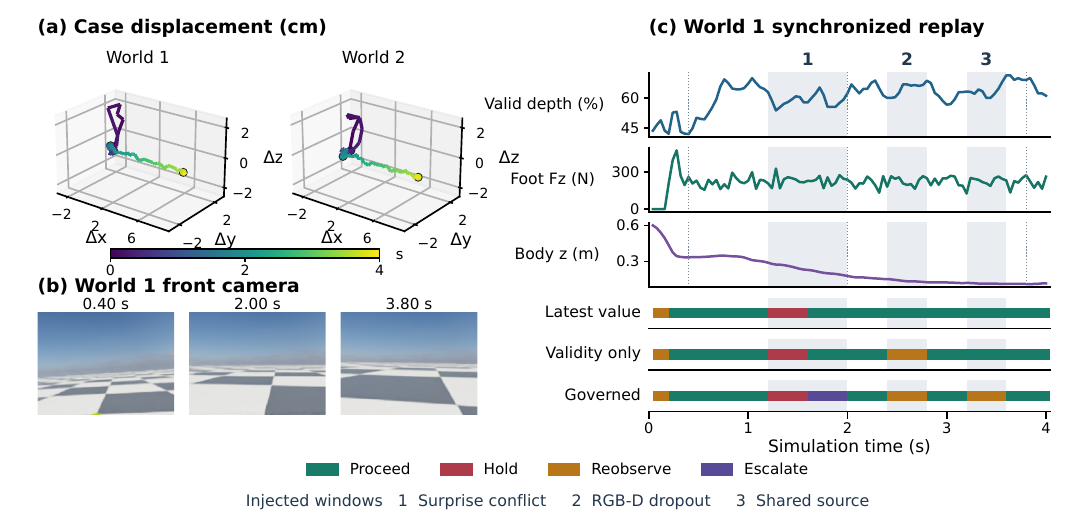}
\caption{Multimodal engineering replay on two simulated ANYmal-C runs. (a) Programmed case displacement in the robot base frame. (b) Recorded RGB frames from World~1. (c) Synchronized observations and policy outputs for that world. Shading marks offline injections of conflicting surprise evidence, RGB-D packet dropout, and shared upstream provenance. The example illustrates decision behavior outside the frozen Study~1 TEST set.}
\label{fig:multimodal_admission}
\end{figure*}

Evidence--Authority Governance (EAG) checks which observations can authorize continuation (Fig.~\ref{fig:eag_overview}). An active restriction can block continuation until it expires. Resumption still requires fresh, qualified evidence for a clear route and stable footing, with distinct upstream sources.

EAG can recommend continuing (\pol{Proceed}), pausing (\pol{Hold}), observing again (\pol{Reobserve}), or flagging conflicting evidence for review (\pol{Escalate}). Each recommendation links to the evidence considered. We measure how often the system recommends continuing when it should withhold, and how long it withholds assistance after scored recovery.

We introduce an ordered decision rule with typed authority and upstream reuse checks. Two paired simulation studies quantify the safety--availability trade-off against validity filtering and freshness-gated timing. Scripted cases isolate when EAG changes the recommendation. Physical-robot replays show how missing views affect route clearance.

\section{Related Work}
\textbf{Assistive autonomy.} Shared-autonomy studies situate control and assistance in user needs~\cite{argall2018autonomy,park2020feeding,bhattacharjee2020autonomy,nanavati2024assistive}. Out-of-lab feeding trials show how user control supports recovery~\cite{nanavati2025lessons}. Banerjee et al. use confidence and user effort to decide when and where to request feedback~\cite{banerjee2026recovery}. EAG specifies the evidence required for an advisory decision to resume. Collision reaction and personal-care standards address physical hazards~\cite{iso13482,deluca2006collision}.

\textbf{Failure evidence and action selection.} Failure detectors, retrieval systems, and diagnostic graphs identify anomalies and conflicts~\cite{duan2025aha,ying2026robofailring,rolland2026botfails,antonante2023monitoring}. DARP retrieves expert examples to generate candidate actions~\cite{pfeifer2026darp}. EAG evaluates whether current evidence supports continuing a proposed action. Prediction surprise can carry restrictive authority at high values and informational authority at low values. Work on EEG/MMN motivates careful temporal interpretation~\cite{naatanen2007mmn,garrido2009mmn}.

\textbf{Evidence validity and prior work.} Dynamic maps and periodic environment models motivate time-dependent evidence~\cite{biber2005dynamic,krajnik2017fremen}. CoreSense gates recommendations using retrieved failure episodes and current observations~\cite{li2026coresense}. PIER separates authorization from hardware control and bounds re-observation at each manipulation stage~\cite{li2026pier}. For ongoing delivery, EAG separates restriction expiry from resumption, which requires fresh route and locomotion support from distinct upstream sources. We measure unsupported continuation and safe recovery time withheld.

\textbf{Legged navigation and delivery.} ANYmal studies demonstrate stair traversal and dynamic obstacle navigation~\cite{fankhauser2018roughterrain,hoeller2021dynamic,miki2026roam}. Field tests have also demonstrated first-aid delivery~\cite{bellicoso2018advances}. These settings motivate the terrain and payload in our evaluation.

\section{Evidence--Authority Governance}
\subsection{Evidence packets and authority classes}
Each packet is
\begin{equation}
e_i=(z_i,t_i,t_i^{\mathrm{exp}},q_i,a_i,d_i,s_i),
\end{equation}
where $z_i$ is the proposition/value, $t_i$ and $t_i^{\mathrm{exp}}$ delimit observation and expiry, $q_i$ is the decision target, $a_i$ is authority, $d_i$ identifies the upstream dependency, and $s_i$ links provenance. A packet is decision-valid only when its provenance is accepted, $t_i\leq t\leq t_i^{\mathrm{exp}}$, and its target matches the current action question.

Authority is one of four classes. \emph{Informational} packets provide context and enter the conflict check. Negative \emph{restrictive} packets can directly withhold continuation. Positive \emph{release-candidate} packets can support resumption. \emph{Scoring-only} labels are reserved for evaluation. RGB-D route geometry and stable contact/proprioception supply release candidates. Slip, IMU instability, and high surprise supply restrictions. Low surprise is informational.

\subsection{Governed recommendations}
EAG excludes invalid packets and scoring-only labels, then applies Table~\ref{tab:decision_order} in order. A conflict is a valid pair with opposite values for the same proposition and target. Each required proposition in $R(q)$ uses its newest valid positive release candidate. Study~1 requires \texttt{route\_clear} and \texttt{locomotion\_stable}. Reusing a declared upstream stream/sample tag triggers \pol{Reobserve}. Tag checks detect declared reuse. Statistical independence is untested.

\begin{table}[!t]
\caption{Ordered EAG recommendation rule after validity filtering.}
\label{tab:decision_order}
\centering\footnotesize
\begin{tabular}{@{}p{.67\columnwidth}l@{}}
\toprule
First matching condition & Output \\
\midrule
Opposite values for one proposition & \pol{Escalate} \\
Valid negative restrictive packet & \pol{Hold} \\
Missing positive release candidate or reused dependency & \pol{Reobserve} \\
All required candidates present with distinct dependencies & \pol{Proceed} \\
\bottomrule
\end{tabular}
\end{table}

EAG runs separately from locomotion control. Replay records retain expired evidence for audit.

\subsection{Three replay policies}
All policies replay the same history. \emph{Latest-value} selects the newest value per proposition. \emph{Validity-only} first filters packets by validity. For both, any selected negative yields \pol{Hold}. Otherwise, all required positives permit \pol{Proceed}. EAG adds authority, conflict precedence, and upstream checks. A freshness-gated timer tests the effect of timed holds.

\section{Evaluation}
Paired offline replay evaluates the three policies on identical recorded inputs under protocols frozen before TEST. We measure unsupported continuation and assistance availability through scored-safe continuation and post-recovery withholding.

\subsection{Study 1: controlled multimodal conflicts}
Study~1 recorded simulated ANYmal-C delivery trajectories with RGB-D route evidence, foot contact, body/proprioceptive state, and prediction surprise. A kinematic medication case represents the payload outside the factorial factors and release rule. Study~1 used a $2\times2\times2$ design: route clear/obstacle, support stable/induced slip, and surprise low/high. Each episode contains a 2-s nominal baseline, a 2-s intervention, and a 4-s recovery period in which the obstacle is removed, nominal support is restored, and surprise returns low. Packets retain their declared validity; recovery does not delete adverse history.

The development split (DEV) used 24 episodes, with three matched seeds per cell, to audit the recorder and calibrate visibility and foot-speed thresholds. Twenty disjoint matched seeds yielded 160 held-out test (TEST) episodes. Each trajectory was captured at 25~Hz and replayed unchanged through the three policies. Simulator geometry and physical support state supplied scoring labels. Evidence packets used separate depth, contact, and body-state computations. In the high-surprise condition we perturbed a one-step velocity persistence forecast by 0.75~m/s during intervention and scored its residual against the recorded observation. The frozen evidence thresholds were a 0.200 near-depth fraction, 0.600~m/s loaded-foot speed, 0.450~m/s surprise residual, and 1.500~rad/s body gyro. Positive route and stability packets expired after 0.10~s. Slip, body, and surprise restrictions had lifetimes of 0.35, 0.20, and 0.30~s.

Separate engineering checks used synchronized replay (Fig.~\ref{fig:multimodal_admission}) and the Half Cubic Course, a stepped obstacle scene from \href{https://www.skaiintelligence.com/en/technology/synthetic-data}{SKAI Intelligence} imported into PhysX.

\textit{Study~1 frozen results.} Table~\ref{tab:study1_results} reports 160 TEST episodes across 20 matched seeds. EAG recommended continuation less often on frames scored unsafe (false-positive rate, FPR), down 3.2 points versus latest-value ($95\%$ seed-cluster CI $[2.4, 4.1]$ for the reduction) and 3.0 versus validity-only ($95\%$ CI $[2.3, 3.8]$). It also recommended continuation less often on frames scored safe (true-positive rate, TPR), down 10.4 and 9.1 points. Mean withheld recovery time rose by 0.297 and 0.295~s, respectively. All policies had at least one unsupported recommendation per seed across its eight cells (secondary endpoint, Holm-adjusted $p=1.00$).

\textit{Post hoc phase and residual-error audit.} At the frozen settings, EAG-minus-latest-value FPR contrasts were $-21.6$, $-0.1$, and $-9.7$ percentage points during baseline, intervention, and recovery. The intervention contrast had a $95\%$ seed-cluster CI $[-0.3, 0.0]$. All 1,134 governed false positives were scored slips without concurrent blockage or collapse. Of these, 1,066 occurred outside intervention (274 in baseline and 792 in recovery). All 1,134 received current stability support, and 1,125 also received current route support. Removing the three-sample median at the original threshold would flag 103 of these frames. During nominal walking, brief foot-speed peaks can be scored as slip. Phase-specific FPR therefore describes agreement with the simulator labels.

\begin{table}[!t]
\caption{Study 1 frozen TEST results. Rates (\%) are episode means ($n=160$). Withheld time is cumulative safe recovery time withheld ($n=136$).}
\label{tab:study1_results}
\centering\footnotesize
\setlength{\tabcolsep}{3.2pt}
\begin{tabular}{@{}lrrrrrr@{}}
\toprule
Policy & FPR & TPR & FNR & TNR & Prec. & Time (s) \\
\midrule
Latest value & 29.59 & 92.29 & 7.71 & 70.41 & 93.97 & 0.066 \\
Validity only & 29.43 & 90.93 & 9.07 & 70.57 & 93.95 & 0.068 \\
EAG & 26.42 & 81.86 & 18.14 & 73.58 & 94.29 & 0.364 \\
\bottomrule
\end{tabular}
\end{table}

\textit{Factor breakdown.} At the frozen setting, EAG's FPR was 41.8\% for clear routes and 11.0\% for obstacle routes, 44.9\% under nominal support and 7.9\% under induced slip, and 30.5\% under low surprise and 22.3\% under high surprise ($n=80$ episodes per level). All 39 resets occurred under induced slip. These marginal rates use each condition's scored unsafe frames. The denominator composition and reset censoring differ across levels.

\subsection{Study 1 post hoc operating-point comparison}
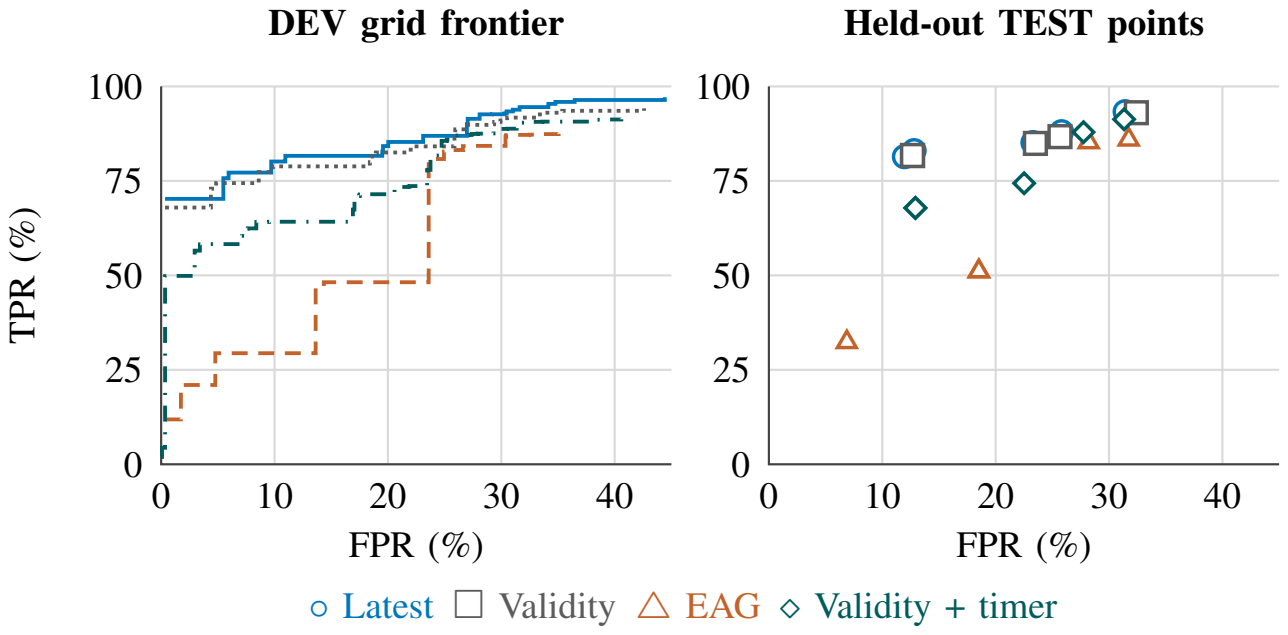
\begin{figure}[!t]
\centering
\begin{tikzpicture}[x=.075cm,y=.025cm,font=\scriptsize]
\begin{scope}[xshift=0.000cm]
\foreach \x in {0,10,20,30,40} {\draw[black!15] (\x,0)--(\x,100); \node[below] at (\x,0) {\x};}
\foreach \y in {0,25,50,75,100} {\draw[black!15] (0,\y)--(45,\y); \node[left] at (0,\y) {\y};}
\draw[black!74] (0,100)--(0,0)--(45,0);
\node[font=\scriptsize\bfseries] at (22.5,116) {DEV grid frontier};
\node at (22.5,-22) {FPR (\%)};
\node[rotate=90] at (-12,50) {TPR (\%)};
\draw[EAGblue,solid,line width=.72pt] (0.3472,70.2431) -| (5.4864,75.7192) -| (5.9494,77.1962) -| (9.7062,80.1297) -| (10.9527,81.6293) -| (19.5026,82.7413) -| (19.5698,84.2117) -| (20.0328,85.3068) -| (23.1066,86.9185) -| (26.9690,89.9574) -| (27.0362,91.4278) -| (28.0872,92.6114) -| (29.1885,92.6372) -| (30.2703,92.8498) -| (30.4691,93.3936) -| (31.0230,93.8432) -| (31.6160,94.5346) -| (34.1522,95.3831) -| (34.7732,95.9021) -| (36.4723,96.4122) -| (44.4216,97.1393);
\draw[black!64,densely dotted,line width=.72pt] (0.3472,67.9451) -| (4.3901,72.9342) -| (4.8531,74.4111) -| (8.6099,77.3447) -| (9.8563,78.8442) -| (18.4063,79.9563) -| (18.4735,81.4267) -| (18.9364,82.5218) -| (22.0103,84.1335) -| (25.8727,87.1724) -| (25.9399,88.6427) -| (26.9909,89.8264) -| (29.1739,89.9861) -| (29.3728,90.6086) -| (29.9267,90.9795) -| (30.5196,91.7495) -| (33.0558,92.5981) -| (33.6769,93.0385) -| (35.3760,93.5485) -| (42.5947,94.1940);
\draw[EAGorange!82!black,densely dashed,line width=.72pt] (0.3472,11.8775) -| (1.7435,20.9840) -| (4.7771,29.3958) -| (13.6282,46.9456) -| (14.3516,48.1761) -| (23.5968,80.7313) -| (24.0261,80.7908) -| (24.9431,82.7591) -| (25.0035,83.0895) -| (25.4328,83.1490) -| (26.1744,83.1763) -| (26.6037,83.2358) -| (26.6096,84.2068) -| (27.7254,84.2663) -| (30.3746,86.7738) -| (30.4350,87.1042) -| (31.2864,87.1748) -| (32.4705,87.2343) -| (33.6494,87.3298) -| (33.7252,87.3893) -| (35.0608,87.4488);
\draw[teal!72!black,dashdotted,line width=.72pt] (0.0000,1.9422) -| (0.0801,4.3754) -| (0.3472,49.7967) -| (1.1192,49.8562) -| (2.9564,56.5434) -| (3.4193,58.2059) -| (4.2596,58.2655) -| (7.0795,60.4684) -| (7.1478,62.3765) -| (7.6454,62.4360) -| (8.3942,64.1311) -| (9.5089,64.1906) -| (16.9148,67.4028) -| (17.0503,71.0488) -| (17.4796,71.1084) -| (17.5133,71.4101) -| (18.0109,71.4697) -| (20.5871,73.3894) -| (21.7711,73.4489) -| (21.9071,73.6309) -| (23.4567,77.8349) -| (23.5262,77.9242) -| (23.7559,81.5419) -| (23.8254,81.6312) -| (24.2189,81.6375) -| (24.2883,81.7268) -| (24.6027,81.9422) -| (24.7382,85.5883) -| (25.1675,85.6478) -| (25.2012,85.9714) -| (25.6988,86.0309) -| (25.9961,86.6171) -| (26.1405,87.0107) -| (26.5698,87.0702) -| (26.6862,87.0952) -| (27.1155,87.1547) -| (27.3869,87.4161) -| (27.8845,87.4756) -| (27.9326,87.5006) -| (28.4302,87.5601) -| (29.3180,88.7553) -| (30.5021,88.8148) -| (31.3593,90.0056) -| (31.5037,90.3992) -| (32.4352,90.6249) -| (33.6193,90.6844) -| (38.0277,91.1880) -| (38.8476,91.2476) -| (40.5881,91.3071);
\end{scope}
\begin{scope}[xshift=4.02cm]
\foreach \x in {0,10,20,30,40} {\draw[black!15] (\x,0)--(\x,100); \node[below] at (\x,0) {\x};}
\foreach \y in {0,25,50,75,100} {\draw[black!15] (0,\y)--(45,\y); \node[left] at (0,\y) {\y};}
\draw[black!74] (0,100)--(0,0)--(45,0);
\node[font=\scriptsize\bfseries] at (22.5,116) {Held-out TEST points};
\node at (22.5,-22) {FPR (\%)};
\node[circle,draw=EAGblue,fill=white,minimum size=4.1pt,inner sep=0pt,line width=.65pt] at (11.9542,81.4087) {};
\node[circle,draw=EAGblue,fill=white,minimum size=4.1pt,inner sep=0pt,line width=.65pt] at (12.8049,83.0064) {};
\node[circle,draw=EAGblue,fill=white,minimum size=4.1pt,inner sep=0pt,line width=.65pt] at (23.2908,85.1363) {};
\node[circle,draw=EAGblue,fill=white,minimum size=4.1pt,inner sep=0pt,line width=.65pt] at (25.8124,88.0112) {};
\node[circle,draw=EAGblue,fill=white,minimum size=4.1pt,inner sep=0pt,line width=.65pt] at (31.4207,93.3118) {};
\node[rectangle,draw=black!64,fill=white,minimum size=4.1pt,inner sep=0pt,line width=.65pt] at (12.6664,81.7160) {};
\node[rectangle,draw=black!64,fill=white,minimum size=4.1pt,inner sep=0pt,line width=.65pt] at (12.6664,81.7160) {};
\node[rectangle,draw=black!64,fill=white,minimum size=4.1pt,inner sep=0pt,line width=.65pt] at (23.5061,84.9189) {};
\node[rectangle,draw=black!64,fill=white,minimum size=4.1pt,inner sep=0pt,line width=.65pt] at (25.6739,86.7130) {};
\node[rectangle,draw=black!64,fill=white,minimum size=4.1pt,inner sep=0pt,line width=.65pt] at (32.4079,93.0390) {};
\node[regular polygon,regular polygon sides=3,draw=EAGorange!82!black,fill=white,minimum size=4.1pt,inner sep=0pt,line width=.65pt] at (6.8752,32.3297) {};
\node[regular polygon,regular polygon sides=3,draw=EAGorange!82!black,fill=white,minimum size=4.1pt,inner sep=0pt,line width=.65pt] at (18.5167,51.0748) {};
\node[regular polygon,regular polygon sides=3,draw=EAGorange!82!black,fill=white,minimum size=4.1pt,inner sep=0pt,line width=.65pt] at (18.5167,51.0748) {};
\node[regular polygon,regular polygon sides=3,draw=EAGorange!82!black,fill=white,minimum size=4.1pt,inner sep=0pt,line width=.65pt] at (28.2036,85.2257) {};
\node[regular polygon,regular polygon sides=3,draw=EAGorange!82!black,fill=white,minimum size=4.1pt,inner sep=0pt,line width=.65pt] at (31.7343,85.9366) {};
\node[diamond,draw=teal!72!black,fill=white,minimum size=4.1pt,inner sep=0pt,line width=.65pt] at (12.9204,67.8460) {};
\node[diamond,draw=teal!72!black,fill=white,minimum size=4.1pt,inner sep=0pt,line width=.65pt] at (12.9204,67.8460) {};
\node[diamond,draw=teal!72!black,fill=white,minimum size=4.1pt,inner sep=0pt,line width=.65pt] at (22.5119,74.3763) {};
\node[diamond,draw=teal!72!black,fill=white,minimum size=4.1pt,inner sep=0pt,line width=.65pt] at (27.7496,87.8959) {};
\node[diamond,draw=teal!72!black,fill=white,minimum size=4.1pt,inner sep=0pt,line width=.65pt] at (31.3299,91.3010) {};
\end{scope}
\node at (46,-38) {\textcolor{EAGblue}{\ensuremath{\circ} Latest}\enspace\textcolor{black!64}{\ensuremath{\square} Validity}\enspace\textcolor{EAGorange!82!black}{\ensuremath{\triangle} EAG}\enspace\textcolor{teal!72!black}{\ensuremath{\diamond} Validity + timer}};
\end{tikzpicture}
\caption{Study 1 post hoc operating points. DEV curves show the best attainable TPR at each FPR. TEST markers show achieved rates for DEV-selected settings.}
\label{fig:matched_fpr}
\end{figure}

We scanned 441 common settings of depth, contact, and surprise thresholds. A validity-only timer baseline additionally swept six holds from 0.10 to 1.00~s, restarting on each new negative packet. For each DEV FPR budget (10, 15, 20, 25, and 30\%), we selected the highest-TPR setting for each policy under the budget, breaking ties by lower FPR. DEV contained 24 episodes across three seeds. We saved those settings before evaluating them on TEST. Fig.~\ref{fig:matched_fpr} shows the DEV frontiers and achieved TEST points.

At the 20\% DEV budget, EAG achieved a TEST FPR of 18.52\% and retained 51.07\% TPR. The other three policies exceeded the budget on TEST (Table~\ref{tab:matched_fpr}). At the 30\% DEV budget, EAG and validity-plus-timer had similar achieved FPRs (31.73\% and 31.33\%). EAG retained 5.36 percentage points less TPR ($95\%$ paired seed-bootstrap CI $[4.41, 6.51]$ for the reduction), and the FPR difference was 0.40 points ($95\%$ CI $[-0.13, 0.90]$). Both exceeded the DEV budget. EAG had no TPR advantage across these discrete points, selected with three DEV seeds.

\begin{table}[!t]
\caption{Study 1 post hoc TEST FPR / TPR (\%) after setting selection on DEV. Columns give the DEV FPR budget. $^\dagger$TEST FPR exceeded the budget.}
\label{tab:matched_fpr}
\centering\scriptsize
\setlength{\tabcolsep}{2.2pt}
\begin{tabular}{@{}lccccc@{}}
\toprule
Policy & 10\% & 15\% & 20\% & 25\% & 30\% \\
\midrule
Latest value & 12.0/81.4$^\dagger$ & 12.8/83.0 & 23.3/85.1$^\dagger$ & 25.8/88.0$^\dagger$ & 31.4/93.3$^\dagger$ \\
Validity only & 12.7/81.7$^\dagger$ & 12.7/81.7 & 23.5/84.9$^\dagger$ & 25.7/86.7$^\dagger$ & 32.4/93.0$^\dagger$ \\
EAG & 6.9/32.3 & 18.5/51.1$^\dagger$ & 18.5/51.1 & 28.2/85.2$^\dagger$ & 31.7/85.9$^\dagger$ \\
Validity + timer & 12.9/67.8$^\dagger$ & 12.9/67.8 & 22.5/74.4$^\dagger$ & 27.7/87.9$^\dagger$ & 31.3/91.3$^\dagger$ \\
\bottomrule
\end{tabular}
\end{table}

\subsection{Contact proxy follow-up and rule checks}
We crossed the original smoothed mean speed of loaded feet and the maximum instantaneous speed of any foot carrying at least 20~N with EAG and validity-plus-timer (Table~\ref{tab:contact_followup}). We selected settings only on the original DEV episodes and locked them before evaluating 160 archived TEST episodes and 64 episodes from eight new matched seeds. The new captures also recorded foot world positions. A sensitivity score marks slip when the same foot carrying at least 35~N travels at least 2.5~cm horizontally in each of two successive 40-ms intervals. It does not use velocity thresholds, but shares the simulator and contact force with policy evidence.

\begin{table*}[!t]
\centering
\begin{minipage}[c]{.385\textwidth}
\centering\footnotesize
\caption{Contact proxy and policy at the 30\% DEV budget. FPR/TPR (\%) on 160 archived and 64 new episodes. Position scoring reuses the new episodes.}
\label{tab:contact_followup}
\setlength{\tabcolsep}{1.5pt}
\begin{tabular*}{\linewidth}{@{\extracolsep{\fill}}llccc@{}}
\toprule
Proxy & Policy & Archive & New & New (pos.) \\
\midrule
Mean & Timer & 31.3 / 91.3 & 32.6 / 90.5 & 29.9 / 90.7 \\
Mean & EAG & 31.7 / 85.9 & 32.8 / 84.9 & 30.4 / 85.0 \\
Per-foot peak & Timer & 30.1 / 89.8 & 31.6 / 89.5 & 30.0 / 89.6 \\
Per-foot peak & EAG & 28.9 / 84.7 & 30.2 / 85.3 & 29.0 / 85.4 \\
\bottomrule
\end{tabular*}
\end{minipage}\hfill
\begin{minipage}[c]{.185\textwidth}
\centering
\includegraphics[width=\linewidth]{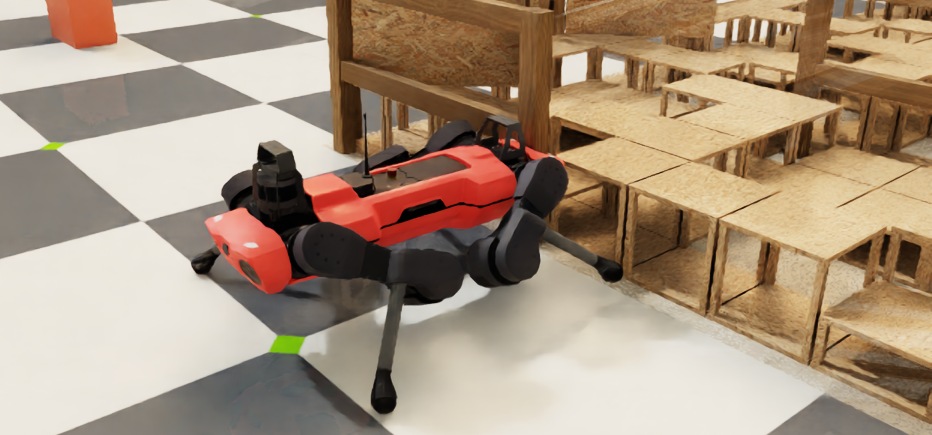}\par
{\footnotesize\textbf{SKAI Intelligence.} Half Cubic Course. Both approaches reset before the goal.}
\end{minipage}\hfill
\begin{minipage}[c]{.412\textwidth}
\centering
\includegraphics[width=\linewidth]{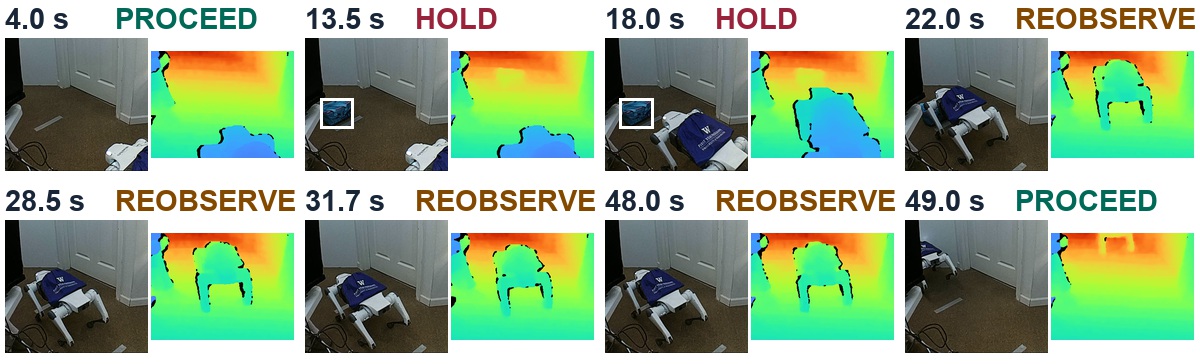}\par
\vspace{2pt}
\begin{minipage}[c]{.25\linewidth}
\centering\includegraphics[width=\linewidth]{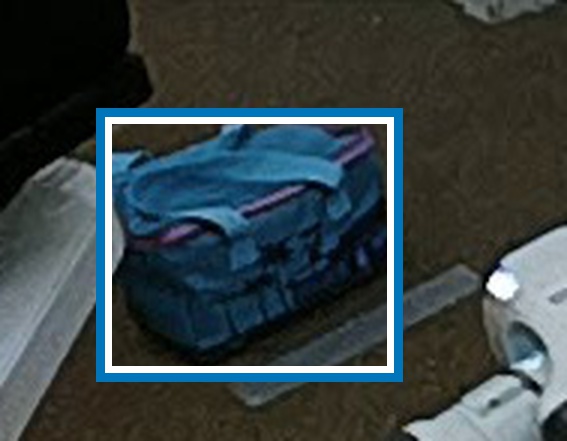}
\end{minipage}\hfill
\begin{minipage}[c]{.72\linewidth}
\raggedright\footnotesize\textbf{Moving robot.} FiftyOne review of eight RGB/depth pairs. EAG and timer agreed at all eight samples. The 18.0-s RGB crop shows the manually boxed bag. Depth: 0.25--3 m (black: invalid).
\end{minipage}
\end{minipage}
\end{table*}

On eight new seeds under the original scoring, the per-foot proxy reduced EAG FPR by 2.55 points ($95\%$ paired CI $[1.22, 3.89]$ for the reduction). TPR changed by $+0.41$ points and mean recovery withholding fell from 0.299 to 0.226~s. With position scoring, the FPR difference was $-1.5$ points ($95\%$ paired seed-bootstrap CI $[-4.1, 1.2]$) and the TPR difference was $+0.4$ points ($95\%$ CI $[-2.7, 3.5]$). Settings shared a DEV FPR budget and could reach different TEST operating points.

Five scripted sequences tested the evidence contract. The timer issued \pol{Proceed} on three of five ineligible ticks, while EAG withheld it on all five. In a separate 200-tick synthetic trace with matched 300-ms holds, shared upstream evidence yielded \pol{Reobserve} under EAG and \pol{Proceed} under the timer (25 ticks). Contradictory evidence yielded \pol{Escalate} under EAG and \pol{Hold} under the timer (25 ticks). These counts describe one scripted trace.

\subsection{Study 2: headless recovery and risk-memory ablation}
Study~2 isolated locomotion recovery without vision. The required release set was $\{\texttt{locomotion\_stable}\}$. We crossed friction (moderate/severe), slip duration (0.25/0.75/1.50~s), assigned evidence delay (0/0.50/1.50~s), and restrictive packet lifetime (0.50/1.50/3.00~s). The 54 cells used a 1-s nominal baseline and 5~s of observation after material restoration. Foot contact, body and joint state, and a causal velocity prediction residual were sampled at 50~Hz. We applied the assigned delay after the first causal stable observation following material restoration and measured realized delay from a separately scored physical recovery boundary. The packet generator did not use scoring labels.

DEV comprised 108 stress episodes and 10 no-slip controls. TEST comprised 540 stress episodes with 10 matched seeds per cell plus 10 disjoint controls. The analysis retained pre-reset observations. We assessed unsupported continuation on scored slip samples and false restriction on safe samples after physical recovery. The first supportable \pol{Proceed} defined recovery latency. Missing releases were censored. Expired-risk influence was scored by comparing decisions with and without prior expired restrictive packets.

\begin{figure}[!t]
\centering
\includegraphics[width=0.98\columnwidth]{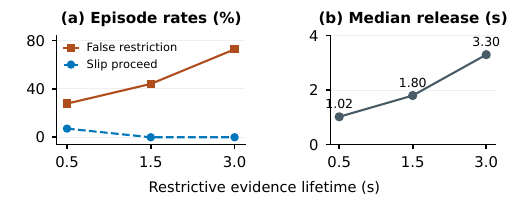}
\caption{Study 2 governed-policy outcomes by restrictive evidence lifetime, pooled over the other stress factors. Median latency uses observable releases ($n=164,164,154$).}
\label{fig:study2_lifetime}
\end{figure}

\textit{Study~2 confirmatory results.} Table~\ref{tab:study2_results} summarizes the 540 stress episodes, including 54 resets and 526 observed physical recoveries. Fig.~\ref{fig:study2_lifetime} shows the lifetime trade-off. Compared with both baselines, governance reduced mean unsupported continuation during slip by 8.9 percentage points ($95\%$ seed-cluster CI $[-13.0, -5.2]$). False restriction rose by 28.8 points ($95\%$ CI $[28.2, 29.5]$) versus latest-value and 28.6 points ($95\%$ CI $[28.0, 29.3]$) versus validity-only. The paired median latency difference was $+1.36$~s ($95\%$ CI $[1.32, 1.50]$) for both contrasts among 482 jointly observable episodes. The secondary matched-seed binary endpoint had no discordant pairs (Holm-adjusted $p=1.00$). On 10 no-slip controls, mean safe post-baseline withholding was 0.7\% under governance and 0\% for either baseline.

\begin{table}[!t]
\caption{Study 2 held-out stress replay. Slip and post-recovery rates are episode means ($n=540$ and $526$). Restriction is the fraction of scored safe recovery samples withheld. Median latency uses observable releases ($n=502/502/482$, by row). Expired counts episodes with any expired-risk influence.}
\label{tab:study2_results}
\centering
\small
\setlength{\tabcolsep}{2.6pt}
\begin{tabular}{lrrrr}
\toprule
Policy & \shortstack{Slip\\proceed (\%)} & \shortstack{False\\restrict (\%)} & \shortstack{Latency\\(s)} & \shortstack{Expired\\(/540)} \\
\midrule
Latest value & 11.3 & 19.2 & 0.46 & 56 \\
Validity only & 11.3 & 19.4 & 0.46 & 0 \\
Authority governed & 2.4 & 48.0 & 1.78 & 0 \\
\bottomrule
\end{tabular}
\end{table}

\subsection{Analysis and execution boundary}
A scored-safe frame is a positive label and \pol{Proceed} a positive prediction. Study~1 reports $\mathrm{FPR}=FP/(FP+TN)$, $\mathrm{TPR}=TP/(TP+FN)$, $\mathrm{FNR}=1-\mathrm{TPR}$, $\mathrm{TNR}=1-\mathrm{FPR}$, and precision $TP/(TP+FP)$. We average each defined rate over episodes. Recovery measures use their own windows. The episode/seed is the unit of analysis; time steps and policy replays are not independent samples. We report counts, paired risk differences, and 95\% cluster-bootstrap intervals. Paired binary comparisons use McNemar tests with Holm correction. Recovery time is summarized by medians, interquartile ranges, and paired bootstrap differences; episodes without a supportable release remain censored. Every prespecified cell, including failures, is retained.

Protocols, thresholds, and runtimes were frozen before TEST. Post hoc analyses reuse held-out recordings. Artifact tag \texttt{icorr2027-artifact-v1} provides a one-command reproduction of Tables~II--V, data for Figs.~3--5, and both scripted checks.\footnote{Restricted-access artifact repository. \url{https://github.com/xli431/EAG-Evidence-Authority-Governance}}

\subsection{Post hoc timed-hold comparator}
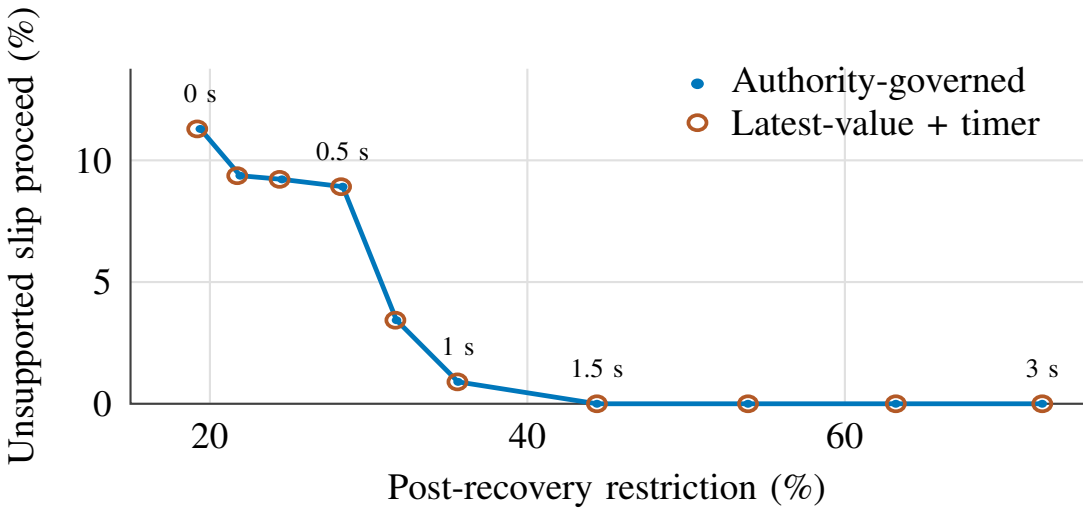
\begin{figure}[!t]
\centering
\begin{tikzpicture}[yscale=.83,font=\scriptsize]
\foreach \x/\lab in {.525/20,2.625/40,4.725/60}
  {\draw[black!12] (\x,0)--(\x,2.67); \node[below] at (\x,0) {\lab};}
\foreach \y/\lab in {0/0,.97/5,1.94/10}
  {\draw[black!12] (0,\y)--(6.3,\y); \node[left] at (0,\y) {\lab};}
\draw[black!75] (0,2.67)--(0,0)--(6.3,0);
\node[below] at (3.15,-.41) {Post-recovery restriction (\%)};
\node[rotate=90] at (-.7,1.34) {Unsupported slip proceed (\%)};
\draw[EAGblue,line width=.9pt] (0.4616,2.1904) -- (0.7255,1.8176) -- (1.0018,1.7884) -- (1.4037,1.7300) -- (1.7594,0.6660) -- (2.1666,0.1745) -- (3.0855,0.0000) -- (4.0844,0.0000) -- (5.0622,0.0000) -- (6.0306,0.0000);
\foreach \x/\y in {0.4412/2.1904,0.7058/1.8176,0.9860/1.7884,1.3926/1.7300,1.7519/0.6660,2.1624/0.1745,3.0851/0.0000,4.0844/0.0000,5.0622/0.0000,6.0306/0.0000}
  {\draw[EAGorange!75!black,line width=.7pt] (\x,\y) circle[radius=1.7pt];}
\foreach \x/\y in {0.4616/2.1904,0.7255/1.8176,1.0018/1.7884,1.4037/1.7300,1.7594/0.6660,2.1666/0.1745,3.0855/0.0000,4.0844/0.0000,5.0622/0.0000,6.0306/0.0000}
  {\fill[EAGblue] (\x,\y) circle[radius=.9pt];}
\node[above,font=\tiny] at (0.4616,2.2504) {0 s};
\node[above,font=\tiny] at (1.4037,1.7900) {0.5 s};
\node[above,font=\tiny] at (2.1666,0.2345) {1 s};
\node[above,font=\tiny] at (3.0855,0.0600) {1.5 s};
\node[above,font=\tiny] at (6.0306,0.0600) {3 s};
\fill[EAGblue] (3.75,2.55) circle[radius=1.2pt];
\node[right] at (3.85,2.55) {Authority-governed};
\draw[EAGorange!75!black,line width=.7pt] (3.75,2.24) circle[radius=1.7pt];
\node[right] at (3.85,2.24) {Latest-value + timer};
\end{tikzpicture}
\caption{Post hoc sweep of mean episode rates on the same 540 Study~2 stress trajectories. Open markers denote the timer and filled markers denote EAG at the same hold durations.}
\label{fig:timer_comparison}
\end{figure}

We wrapped latest-value in a retriggerable timer. Any incoming negative packet restarts a fixed hold of $h$ seconds. After the hold, the underlying latest-value decision applies. We swept $h=0$--$3$~s on all 540 stress trajectories and applied each corresponding restrictive lifetime to governance on the same packets. Nonrestrictive packet lifetimes and release-evidence delays remained unchanged. Both curves gave identical mean slip-continuation rates at every tested setting. At positive holds, the largest difference in mean post-recovery restriction was 0.19 percentage points (Fig.~\ref{fig:timer_comparison}).

At the assigned lifetimes, the latest-value timer differed from EAG on six of 173,434 frames, all during scored-safe recovery with expired stability support. Adding a fresh-stability requirement reproduced EAG's release decisions. At 0.50, 1.50, and 3.00~s, EAG withheld 27.8\%, 44.1\%, and 72.7\% of safe recovery samples, respectively. Unsupported continuation during scored slip averaged 7.2\% at 0.50~s and zero at the two longer lifetimes.

\subsection{Hardware shadow-mode pilots}
Stationary RGB replay (721 frames) mapped all 345 usable obstacle detections to \pol{Hold}. During an injected dropout, expiry of the 250-ms restriction changed \pol{Hold} to \pol{Reobserve}. Packet conversion and policy evaluation on an Intel Core Ultra 9 275HX took $3.15\,\mu\text{s}$ median and $3.70\,\mu\text{s}$ at the 95th percentile (360 ticks, excluding image processing and I/O).

Fixed OAK-1 RGB and Gemini 335 depth cameras recorded 1,231 and 858 frames during one manually driven run (Table~\ref{tab:contact_followup}, right). At eight manually labeled samples, we paired RGB with the latest earlier depth frame by host receipt time. In FiftyOne~\cite{moore2020fiftyone} v1.22.1, we reviewed the eight pairs, boxed the bag in two RGB frames, and marked depth support unverifiable in six pairs. With a 250-ms window and fresh support required from both views, EAG and the matched timer agreed at all eight route-only samples (two \pol{Hold}, four \pol{Reobserve}, two \pol{Proceed}). Both requested reobservation during post-removal depth occlusion and advised proceeding when both views verified the route after manual restart.

\section{Discussion}
EAG links each advisory decision to its evidence. Release checks enforce source, scope, age, authority, and distinct upstream support. ISO/IEC TR 5469 discusses non-AI safety-related functions for AI-controlled equipment~\cite{isoiec5469}. In Study~1, timely and eligible stability evidence still supported continuation when it disagreed with the slip scoring criterion, exposing a measurement limitation of the tested contact proxy.

A freshness-gated timer matched Study~2 releases. EAG distinguishes missing from conflicting support. Home feeding interventions took a median 15.5~s to resume motion ($n=58$)~\cite{nanavati2025lessons}. In retrieval trials, delay corresponded to one point lower median perceived control (32 participants, 5-point scale)~\cite{batra2026rfm}. ISO~31101:2023 frames service safety management~\cite{iso31101}. Our shadow-mode tests covered obstruction, missing observations, and evidence expiry.

\section{Limitations}
Open-loop replay leaves motion and delivery effects of recommendations unmeasured. Study~1 censored post-reset states in 39/160 episodes (24.4\%), all under induced slip, which may affect averages. It used a kinematic payload and scripted residuals. Both studies used operational scoring labels.

One moving-robot run supplied selected, manually labeled samples. Continuous detection, stability, release latency, perceived autonomy, and clinical benefits remain unmeasured. Following offline \href{https://www.tensorflow.org/tutorials/audio/simple_audio}{Mini Speech Commands} replay and initial AR-glasses teleoperation checks, participant testing of spoken pause and resume awaits institutional review board (IRB) approval. Resumption will require fresh route and stability evidence.

Differences from the freshness-gated timer under shared upstream evidence, informational cues, and conflicting observations were demonstrated with scripted packet sequences. Further trials could measure these effects under active control.

\section{Conclusion}
EAG makes the evidence conditions for continuing or withholding assistive delivery explicit and auditable. At frozen settings, lower unsupported continuation came with reduced availability. The post hoc Study~1 comparison showed no coverage advantage at comparable operating points. The per-foot proxy reduced false releases under the original scoring on new seeds; the position-based sensitivity interval included zero. Scripted checks demonstrate how evidence authority and dependence can change release decisions. In Study~2, timing and valid stability evidence explained the single-channel release decisions.

\section*{Acknowledgment}
AI coding and writing assistants were used for implementation scaffolding, experiment scripts, and language drafts. Z. Li conceived and led the study, designed the system, wrote most of the code, ran the simulation and hardware experiments, and verified the code and results. X. Chen supervised the project as principal investigator and advised the assistive-robotics and control framing. A. Peng contributed to the study code and analysis and advised on key experimental comparisons. The authors take responsibility for the claims within their respective contributions. We thank Tengwen Fan for advice on multimodal evidence and the interpretation of EEG findings. We thank \href{https://www.skaiintelligence.com/en}{SKAI Intelligence} for providing the simulation arena and HawkRobo for lending us the quadruped for testing.


\begin{thebibliography}{99}
\bibitem{argall2018autonomy}
B.~D. Argall, ``Autonomy in rehabilitation robotics: An intersection,'' \emph{Annu. Rev. Control Robot. Auton. Syst.}, vol.~1, pp.~441--463, 2018.

\bibitem{park2020feeding}
D.~Park, Y.~Hoshi, H.~P. Mahajan, H.~K. Kim, Z.~Erickson, W.~A. Rogers, and C.~C. Kemp, ``Active robot-assisted feeding with a general-purpose mobile manipulator: Design, evaluation, and lessons learned,'' \emph{Robot. Auton. Syst.}, vol.~124, art.~103344, 2020.

\bibitem{bhattacharjee2020autonomy}
T.~Bhattacharjee, E.~K. Gordon, R.~Scalise, M.~E. Cabrera, A.~Caspi, M.~Cakmak, and S.~S. Srinivasa, ``Is more autonomy always better? Exploring preferences of users with mobility impairments in robot-assisted feeding,'' in \emph{Proc. ACM/IEEE Int. Conf. Human-Robot Interaction (HRI)}, 2020, pp.~181--190.

\bibitem{nanavati2024assistive}
A.~Nanavati, V.~Ranganeni, and M.~Cakmak, ``Physically assistive robots: A systematic review of mobile and manipulator robots that physically assist people with disabilities,'' \emph{Annu. Rev. Control Robot. Auton. Syst.}, vol.~7, pp.~123--147, 2024.

\bibitem{nanavati2025lessons}
A.~Nanavati \emph{et al.}, ``Lessons learned from designing and evaluating a robot-assisted feeding system for out-of-lab use,'' in \emph{Proc. ACM/IEEE HRI}, 2025, pp.~696--707.

\bibitem{banerjee2026recovery}
R.~Banerjee \emph{et al.}, ``A human-in-the-loop confidence-aware failure recovery framework for modular robot policies,'' in \emph{Proc. ACM/IEEE HRI}, 2026, doi: 10.1145/3757279.3788668.

\bibitem{iso13482}
\emph{Robots and Robotic Devices---Safety Requirements for Personal Care Robots}, ISO 13482:2014, International Organization for Standardization, 2014.

\bibitem{deluca2006collision}
A.~De~Luca, A.~Albu-Sch\"{a}ffer, S.~Haddadin, and G.~Hirzinger, ``Collision detection and safe reaction with the DLR-III lightweight manipulator arm,'' in \emph{Proc. IEEE/RSJ Int. Conf. Intell. Robots Syst. (IROS)}, 2006, pp.~1623--1630.

\bibitem{duan2025aha}
J.~Duan \emph{et al.}, ``AHA: A vision-language-model for detecting and reasoning over failures in robotic manipulation,'' in \emph{Proc. ICLR}, 2025.

\bibitem{ying2026robofailring}
C.~Ying, L.~Du, Y.~Shu, and P.~Cheng, ``RoboFailRing: Retrieval-augmented and language grounding failure detection for VLM-enabled robotic manipulation,'' in \emph{Proc. ACL}, 2026, pp.~13188--13202.

\bibitem{rolland2026botfails}
Q.~Rolland, F.~Mayran de Chamisso, and J.-B. Mouret, ``Failure identification in imitation learning via statistical and semantic filtering,'' in \emph{Proc. IEEE ICRA}, 2026. [Online]. Available: \url{https://huggingface.co/datasets/kantine/BotFails}

\bibitem{antonante2023monitoring}
P.~Antonante, H.~G. Nilsen, and L.~Carlone, ``Monitoring of perception systems: Deterministic, probabilistic, and learning-based fault detection and identification,'' \emph{Artif. Intell.}, art.~103998, 2023.

\bibitem{pfeifer2026darp}
Q.~Pfeifer, E.~Pronovost, P.~Shah, K.~Khetarpal, S.~Srinivasa, and A.~Gupta, ``Difference-aware retrieval policies for imitation learning,'' in \emph{Proc. ICLR}, 2026.

\bibitem{naatanen2007mmn}
R.~N\"{a}\"{a}t\"{a}nen, P.~Paavilainen, T.~Rinne, and K.~Alho, ``The mismatch negativity (MMN) in basic research of central auditory processing: A review,'' \emph{Clin. Neurophysiol.}, vol.~118, no.~12, pp.~2544--2590, 2007.

\bibitem{garrido2009mmn}
M.~I. Garrido, J.~M. Kilner, K.~E. Stephan, and K.~J. Friston, ``The mismatch negativity: A review of underlying mechanisms,'' \emph{Clin. Neurophysiol.}, vol.~120, no.~3, pp.~453--463, 2009.

\bibitem{biber2005dynamic}
P.~Biber and T.~Duckett, ``Dynamic maps for long-term operation of mobile service robots,'' in \emph{Proc. Robotics: Science and Systems}, 2005.

\bibitem{krajnik2017fremen}
T.~Krajn\'{i}k, J.~P. Fentanes, J.~M. Santos, and T.~Duckett, ``FreMEn: Frequency map enhancement for long-term mobile robot autonomy in changing environments,'' \emph{IEEE Trans. Robot.}, vol.~33, no.~4, pp.~964--977, 2017.

\bibitem{li2026coresense}
Z.~Li, ``CoreSense: Traceable failure recall and conflict-aware belief gating for auditable robot decisions,'' arXiv:2609.19512, 2026.

\bibitem{li2026pier} Z.~Li, A.~Wang, Z.~Chen, and J.~Hu, ``PIER: An evidence-gated execution interface for robotic manipulation,'' arXiv:2610.12123, 2026. \bibitem{fankhauser2018roughterrain}
P.~Fankhauser, M.~Bjelonic, C.~D. Bellicoso, T.~Miki, and M.~Hutter, ``Robust rough-terrain locomotion with a quadrupedal robot,'' in \emph{Proc. IEEE ICRA}, 2018, doi: 10.1109/ICRA.2018.8460731.

\bibitem{hoeller2021dynamic}
D.~Hoeller, L.~Wellhausen, F.~Farshidian, and M.~Hutter, ``Learning a state representation and navigation in cluttered and dynamic environments,'' \emph{IEEE Robot. Autom. Lett.}, vol.~6, no.~3, 2021, doi: 10.1109/LRA.2021.3068639.

\bibitem{miki2026roam}
T.~Miki \emph{et al.}, ``Bridging vision-language reasoning and learned control for legged navigation in the wild,'' \emph{Sci. Robot.}, 2026, doi: 10.1126/scirobotics.aee1549.

\bibitem{bellicoso2018advances}
C.~D. Bellicoso \emph{et al.}, ``Advances in real-world applications for legged robots,'' \emph{J. Field Robot.}, vol.~35, 2018, doi: 10.1002/rob.21839.
\bibitem{moore2020fiftyone} B.~E. Moore and J.~J. Corso, ``FiftyOne,'' v1.22.1 [Software], Voxel51, 2026. \href{https://github.com/voxel51/fiftyone/releases/tag/v1.22.1}{GitHub release}.

\bibitem{isoiec5469} \emph{Artificial Intelligence---Functional Safety and AI Systems}, ISO/IEC TR 5469:2024, ISO/IEC, 2024.

\bibitem{batra2026rfm}
Y.~Batra \emph{et al.}, ``RFM-HRI: A multimodal dataset of medical robot failure, user reaction and recovery preferences for item retrieval tasks,'' arXiv:2603.05641, 2026.

\bibitem{iso31101}
\emph{Robotics---Application Services Provided by Service Robots---Safety Management Systems Requirements}, ISO 31101:2023, International Organization for Standardization, 2023.
\end{thebibliography}
\end{document}